\documentclass[conference]{IEEEtran}
\IEEEoverridecommandlockouts
\usepackage{cite}
\usepackage{amsmath,amssymb}
\usepackage{graphicx}
\graphicspath{{figures/}}
\usepackage{booktabs}
\usepackage{url}
\usepackage{microtype}
\usepackage{balance}

\title{Production-Scale Explainable AI: An Empirical Study of Cost, Stability, and Explanation Policies}

\author{\IEEEauthorblockN{Öznur Alkan}
\IEEEauthorblockA{\textit{School of Computing}\\
\textit{Dublin City University}\\
Dublin, Ireland\\
\texttt{oznur.alkan@dcu.ie}}
\and
\IEEEauthorblockN{Pierpaolo Dondio}
\IEEEauthorblockA{\textit{School of Computing}\\
\textit{Dublin City University}\\
Dublin, Ireland\\
\texttt{pierpaolo.dondio@dcu.ie}}}

\begin{document}
\maketitle

\begin{abstract}
As machine-learning predictions enter operational workflows, explanations must meet constraints on latency, computational cost, and reliability. However, explainers are often compared mainly by explanation quality, leaving practitioners uncertain about the trade-offs of serving them. In this paper, we evaluate three model families and three post-hoc explainers, examining runtime cost, repeated-run stability, selective explanation policies, and concurrent requests. The results show that the lowest-latency method is also the least repeatable in our stability experiment, while more stable methods require greater computational effort. Selective policies reduce explanation coverage and total demand, but do not make individual explanations intrinsically faster. Explainers and invocation policies should therefore be assessed together against operational and accountability requirements.
\end{abstract}


\section{Introduction}
Explainable AI (XAI) is increasingly used to support model debugging, audit, investigation, and human decision making. Most XAI evaluations, however, are performed offline: an explainer is applied to a fixed collection of instances and assessed using fidelity, stability, or qualitative criteria. In a deployed system, explanation generation is itself a workload. It consumes compute, competes with prediction serving, adds latency, and may be invoked for only a subset of predictions.

This creates a practical systems question: \emph{what happens when an explanation method is moved from an offline notebook into a high-throughput prediction service?} A method can provide useful explanations while being too expensive for every request. Conversely, a low-latency method may produce unstable explanations, limiting its value for audit or debugging. Selective explanation policies introduce another trade-off: lower computational cost can be obtained by reducing explanation coverage.

In this paper, we study runtime XAI where we benchmark 3 models, 3 explainers, 3 small datasets, and 5 policies (135 configurations), measuring latency, stability, fidelity proxies, estimated capacity, sampling sensitivity, and concurrent serving. Offered-rate labels are analytical utilization scenarios, not independent latency experiments. We also provide a monitoring protocol and cost--quality analysis that makes explanation coverage an explicit operational decision.

\section{Related Work}
LIME constructs a local surrogate around an instance and is applicable to arbitrary black-box predictors \cite{ribeiro2016}. SHAP represents feature attribution using Shapley-value-based reasoning and provides an additive explanation framework \cite{lundberg2017}. These methods differ substantially in how explanation computation is performed, making their production cost non-equivalent even when they explain the same model.

Explanation quality is multidimensional. Doshi-Velez and Kim argued for rigorous evaluation of interpretability \cite{doshi2017}, while Guidotti et al. surveyed black-box explanation methods and their evaluation criteria \cite{guidotti2018}. Stability is especially relevant for production systems because repeated executions should not produce arbitrarily different attributions. Alvarez-Melis and Jaakkola studied robustness of explanations under input perturbations \cite{alvarez2018}, and Amparore et al. reported instability in local explanation methods and proposed systematic evaluation with LEAF \cite{amparore2021}. Adebayo et al. further showed that explanation outputs should be subjected to sanity checks rather than accepted on visual plausibility alone \cite{adebayo2018}.

Recent work on tabular XAI evaluation emphasizes that fidelity, robustness, invariance, and related criteria should be considered together rather than collapsed into one score \cite{velmurugan2025}. Amortized methods such as FastSHAP offer an alternative cost lever by learning to approximate Shapley values for repeated inference-time use \cite{fastshap2022}; a direct comparison is outside the present executed experiments. Work on explainability across the MLOps lifecycle similarly motivates evaluating explainability as part of an operational ML system rather than as an isolated post-hoc artifact \cite{tekkesinoglu2026}. Our study complements this literature by focusing on the runtime systems consequences of explanation generation and on the policy decision of \emph{when} to invoke an explanation.

\section{Experimental Methodology}

\subsection{Benchmark Design}
The primary benchmark contains 135 method--model--dataset--policy combinations formed from three model families, three explanation methods, three public datasets, and five explanation policies. Workload-rate scenarios are not counted as independent benchmark configurations because the same isolated service-time measurements are reused to calculate estimated utilization. The models represent different predictive structures: Logistic Regression, Random Forest, and a multilayer perceptron. The explanation methods are LIME, KernelSHAP, and a permutation-based SHAP explainer. The model-agnostic explainers are used to maintain a common experimental interface across model families.

We use fixed seeds, stratified splits, shared held-out instances, bounded SHAP backgrounds, and a local weighted-linear surrogate for LIME.

\subsection{Data, Models, and Workload Matrix}
The primary benchmark uses BreastCancer, WineBinary, and DigitsBinary (image-derived pixel features). A supplemental Adult/Census Income benchmark uses the official split \cite{adultuci}: 32,561 training and 16,281 test rows, 13 retained fields expanded to 104 encoded features after imputation and one-hot encoding. Logistic Regression and Random Forest are evaluated on 50 test instances; this supplemental run is outside the 135-configuration primary matrix. Table~\ref{tab:matrix} summarizes the primary matrix.

\begin{table}[t]
\caption{Experimental benchmark matrix.}
\label{tab:matrix}
\centering
\footnotesize
\begin{tabular}{l p{0.63\columnwidth}}
\toprule
Dimension & Values\\
\midrule
Datasets & BreastCancer, WineBinary, DigitsBinary\\
Models & Logistic Regression, Random Forest, MLP\\
Explainers & LIME, KernelSHAP, PermutationSHAP\\
Policies & All, Uncertainty, Prediction Change, High Risk, Hybrid\\
Primary configurations & 135\\
\bottomrule
\end{tabular}
\end{table}

The primary experiment records service latency, p95 latency, capacity estimates, memory delta, fidelity proxy, and stability. Offered rates only derive utilization proxies; they do not change measured service latency. A separate scheduled-arrival microbenchmark records latency under actual concurrent load.

\subsection{Experimental Controls}
Fixed seeds and shared held-out observations support paired comparisons. Explainers are initialized before concurrency timing. The fair-budget sensitivity analysis records model-evaluation counts for Logistic Regression and Random Forest; it does not claim equal budgets across all model families.

The workload experiments distinguish three quantities. Prediction latency is
the time required to obtain the model output. Explanation latency is measured
after prediction and excludes unrelated client-side work. Offered workload is
the externally specified request rate. This separation prevents a fast model
from appearing to have a cheap explanation simply because prediction itself is
fast.

\subsection{Workloads and Policies}
Five offered-rate values (10--10,000 requests/s) estimate utilization from isolated service times. A separate scheduled-arrival test measures queue wait, service time, end-to-end latency, throughput, and failures under concurrent requests.

Five explanation policies represent different coverage/cost choices: explain
every prediction; explain uncertain predictions; explain when the predicted
class changes; explain high-risk predictions; and a hybrid policy combining
triggers. Coverage is
\begin{equation}
C = \frac{N_{\mathrm{explained}}}{N_{\mathrm{predictions}}}.
\end{equation}

For each request we measure explanation latency separately from prediction
latency. A single-worker sustainable rate is approximated by
$1000/L_{\mathrm{mean}}$ for latency in milliseconds. We use this only as a
capacity proxy; actual concurrency is evaluated separately.

\subsection{Operational Policy Definitions}
The five policies are implemented as orchestration rules outside the explainer.
This separation is deliberate: changing the policy should not require changing
the attribution algorithm. The all-predictions policy provides the upper bound
on coverage. The uncertainty policy triggers when the predicted probability
is close to the classification boundary. Prediction-change triggering compares
the current predicted class with the previous prediction for the same logical
stream. The high-risk policy invokes explanations for a designated high-risk
prediction region. The hybrid policy combines uncertainty and risk/change
signals. Table~\ref{tab:policydefs} summarizes their intended operational
roles.

\begin{table}[t]
\caption{Explanation policies and their production interpretation.}
\label{tab:policydefs}
\centering
\footnotesize
\begin{tabular}{lp{5.0cm}}
\toprule
Policy & Operational interpretation\\
\midrule
All & Maximum coverage; useful for audit or offline capture, highest cost.\\
Uncertainty & Explain predictions near the decision boundary.\\
Prediction change & Explain when the predicted class changes.\\
High risk & Concentrate explanations on a predefined risk region.\\
Hybrid & Combine multiple triggers to obtain intermediate coverage.\\
\bottomrule
\end{tabular}
\end{table}

The policy experiment is intentionally not presented as a learned policy.
Thresholds are fixed for the benchmark so that differences in measured cost
are attributable to coverage rather than to an adaptive controller. A future
production controller could optimize these thresholds using historical review
outcomes or an explicit explanation budget.

\subsection{Fair Computational-Budget Comparison}
A default-parameter latency comparison can be misleading because explanation
methods may perform different numbers of model evaluations. We therefore run a
separate fair-budget experiment in which the number of model evaluations is
instrumented and varied. This experiment covers Logistic Regression and Random
Forest because those implementations expose the required evaluation-count
instrumentation in the current benchmark. It is not used to rank the MLP.

The fair-budget experiment contains 54 observations across model, explainer,
and budget settings. Its purpose is diagnostic: if an apparent latency
advantage disappears after controlling for model evaluations, the result is
better interpreted as a difference in computational strategy rather than an
intrinsic property of the explainer. Figure~\ref{fig:budget} reports this
comparison and should therefore be read together with the native-latency
results in Table~\ref{tab:methods}.

\subsection{Stability and Fidelity}
Each selected instance is explained repeatedly. Explanation stability is measured using pairwise cosine similarity,
\begin{equation}
S(e_i,e_j)=\frac{e_i^\top e_j}{\lVert e_i\rVert_2\lVert e_j\rVert_2}.
\end{equation}
The resulting mean similarity measures repeatability, not semantic correctness. For the fidelity proxy, we set the five features with largest absolute attribution to zero in the standardized feature space and measure the absolute change in predicted positive-class probability. Zero may be off-manifold, so this score is a unitless perturbation proxy, not causal evidence or a complete fidelity metric.

\subsection{Sensitivity and Concurrency}
We vary explanation sample sizes to test whether method rankings survive changes in computational budget. We also submit actual parallel requests through pre-warmed workers at multiple concurrency levels. This distinction is important because isolated latency alone cannot capture contention, initialization, or nonlinear scaling.

\section{Results}

\subsection{Model-Specific Variation}
The aggregate results hide meaningful interaction between explainer and model.
Table~\ref{tab:modelmethod} shows the mean explanation latency, stability, and
fidelity proxy for each model--explainer pair; aggregate uncertainty is shown
in Table~\ref{tab:methods}, with paired tests reported below. LIME remains the lowest-latency
choice for all three models in this benchmark, but the magnitude of its
advantage changes substantially. PermutationSHAP is particularly expensive for
Logistic Regression while being much closer to the other explainers for the
MLP. Stability also varies by model: the same explainer can therefore have a
different operational profile when the predictive model changes.

\begin{table}[t]
\caption{Mean results by predictive model and explanation method.}
\label{tab:modelmethod}
\centering
\scriptsize
\begin{tabular}{llrrr}
\toprule
Model & Explainer & Lat. ms & Stability & Fidelity\\
\midrule
LogReg & KernelSHAP & 5.77 & .56 & .25\\
LogReg & LIME & .85 & .29 & .06\\
LogReg & PermutationSHAP & 44.50 & .73 & .29\\
MLP & KernelSHAP & 6.42 & .58 & .10\\
MLP & LIME & .89 & .41 & .06\\
MLP & PermutationSHAP & 3.74 & .85 & .12\\
RF & KernelSHAP & 18.83 & .66 & .21\\
RF & LIME & 6.70 & .31 & .12\\
RF & PermutationSHAP & 12.54 & .92 & .20\\
\bottomrule
\end{tabular}
\end{table}

This interaction is another reason not to report a single global ranking of
XAI methods. A production recommendation should be conditioned on the model,
the required explanation quality, the serving budget, and the explanation
policy. In particular, the results suggest that benchmarking should be
repeated after a model architecture changes, even when the prediction API and
the explanation API remain unchanged.
\subsection{Aggregate Method Comparison}
Table~\ref{tab:methods} provides an aggregate view across the 45 unique
configurations per method. LIME has the lowest mean explanation latency in this benchmark,
while PermutationSHAP has the largest mean latency and p95 latency. The
stability values in this table are aggregated over the primary experiment and
therefore differ from the dedicated repeated-run experiment in
Section~V-B. This distinction is intentional: the primary stability value
describes the benchmark configurations, whereas the repeated-run experiment
asks how consistently the same instance is explained across independent
executions.

\begin{table}[t]
\caption{Primary-benchmark latency summaries across 45 unique configurations per explainer. Latency is shown as mean / median [Q1, Q3] ms; stability and fidelity are means.}
\label{tab:methods}
\centering
\scriptsize
\begin{tabular}{lccc}
\toprule
Method & Latency mean / median [Q1, Q3] ms & Stability & Fidelity\\
\midrule
LIME & 2.816 / 0.976 [0.637, 6.405] & .337 & .081\\
KernelSHAP & 10.339 / 7.571 [4.938, 17.660] & .602 & .187\\
PermutationSHAP & 20.260 / 4.867 [2.376, 10.262] & .835 & .204\\
\bottomrule
\end{tabular}
\end{table}

The result illustrates why an operational comparison cannot be reduced to
latency alone. PermutationSHAP is roughly an order of magnitude slower than
LIME in mean latency, but its primary-benchmark stability and fidelity proxies
are also higher. These numbers are benchmark-specific and should not be read
as universal rankings.

\subsection{Statistical Analysis}
To avoid pseudoreplication, workload-rate duplicates are collapsed before
inferential tests, leaving 45 paired dataset--model--policy configurations per
explainer pair (135 unique configurations overall). Latency is strongly
right-skewed, particularly for PermutationSHAP, so we report medians and IQRs
alongside means and use paired Wilcoxon signed-rank tests with Holm correction
across the three explainer pairs within each metric. Latency and stability
differences remain significant after correction (all adjusted $p<0.001$).
Fidelity comparisons are significant at adjusted $p<0.05$; the values are
$2.28\times10^{-6}$, $8.33\times10^{-7}$, and $0.0306$ for
LIME--KernelSHAP, LIME--PermutationSHAP, and KernelSHAP--PermutationSHAP,
respectively. The last mean difference is small (0.017).
These tests quantify paired configuration differences only; configurations
share datasets and models and are not independent real-world deployments.

Policy coverage comparisons use the 27 unique dataset--model--explainer
configurations, not repeated workload labels. All-predictions versus hybrid
coverage differs by 0.70 (95\% CI [0.591, 0.809], paired $p<0.001$); uncertainty
versus hybrid differs by -0.233 (95\% CI [-0.312, -0.155], paired $p<0.001$).
The mean-latency difference between uncertainty and hybrid is small (0.144 ms)
and not significant ($p=0.575$). Thus, the clearest policy distinction in
these measurements is coverage, not a claim that policy reduces the service
time of each explanation.

\subsection{Policy-Level Results}
Table~\ref{tab:policies} summarizes the policy trade-off. The all-predictions
policy has 100\% coverage but the largest average explanation latency because
every prediction enters the explanation path. Triggered policies reduce
coverage sharply. The hybrid policy provides a middle point in this benchmark,
with approximately 30\% coverage and 6.43 ms mean explanation latency.

\begin{table}[t]
\caption{Aggregate policy trade-offs across primary configurations.}
\label{tab:policies}
\centering
\footnotesize
\setlength{\tabcolsep}{3pt}
\begin{tabular}{lrrrr}
\toprule
Policy & Coverage & Mean ms$^{*}$ & Fidelity & Stability\\
\midrule
All & 1.000 & 29.348 & 0.123 & 0.601\\
Uncertainty & 0.067 & 6.573 & 0.108 & 0.615\\
Prediction change & 0.044 & 6.696 & 0.170 & 0.588\\
High risk & 0.222 & 6.645 & 0.193 & 0.574\\
Hybrid & 0.300 & 6.429 & 0.192 & 0.577\\
\bottomrule
\end{tabular}
\end{table}

The latency column is conditional on the policy-selected instances and should not be interpreted as a causal speed-up. A per-explainer decomposition identifies the source of the aggregate gap: KernelSHAP averages 10.28 ms for all predictions and 10.11--10.56 ms for triggered policies; LIME averages 2.80 ms and 2.67--2.95 ms, respectively; PermutationSHAP averages 74.96 ms for the all-policy sample but 6.30--6.78 ms for triggered samples. Thus, the aggregate 29.35 versus 6.43 ms contrast is driven primarily by the selected instances and small per-policy samples for PermutationSHAP, not by the policy making the same explanation intrinsically faster. The policy's direct operational effect is coverage and total explanation demand; load-dependent queueing is evaluated separately.
\subsection{Computational Cost}
\begin{figure}[t]
\centering
\includegraphics[width=\columnwidth]{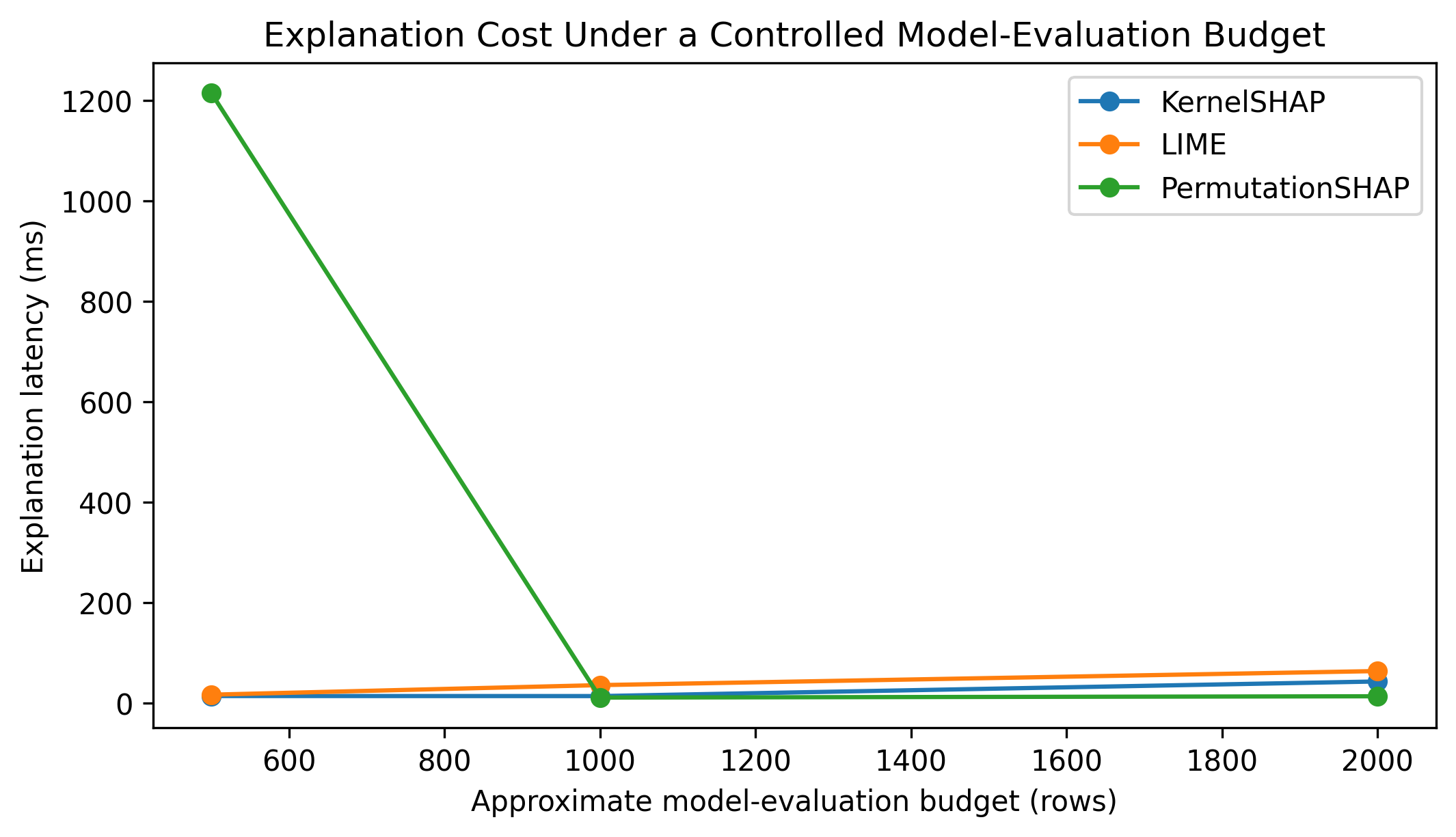}
\caption{Explanation latency under a controlled model-evaluation budget.}
\label{fig:budget}
\end{figure}

Figure~\ref{fig:budget} shows the controlled-budget comparison. The central observation is that raw latency and computational budget need not induce the same ranking. LIME is consistently attractive when response time is the dominant constraint, while SHAP explainers can trade additional computation for different explanation behavior. Consequently, comparing explainers only at their default sampling settings can obscure the engineering trade-off.

\subsection{Stability}
\begin{figure}[t]
\centering
\includegraphics[width=\columnwidth]{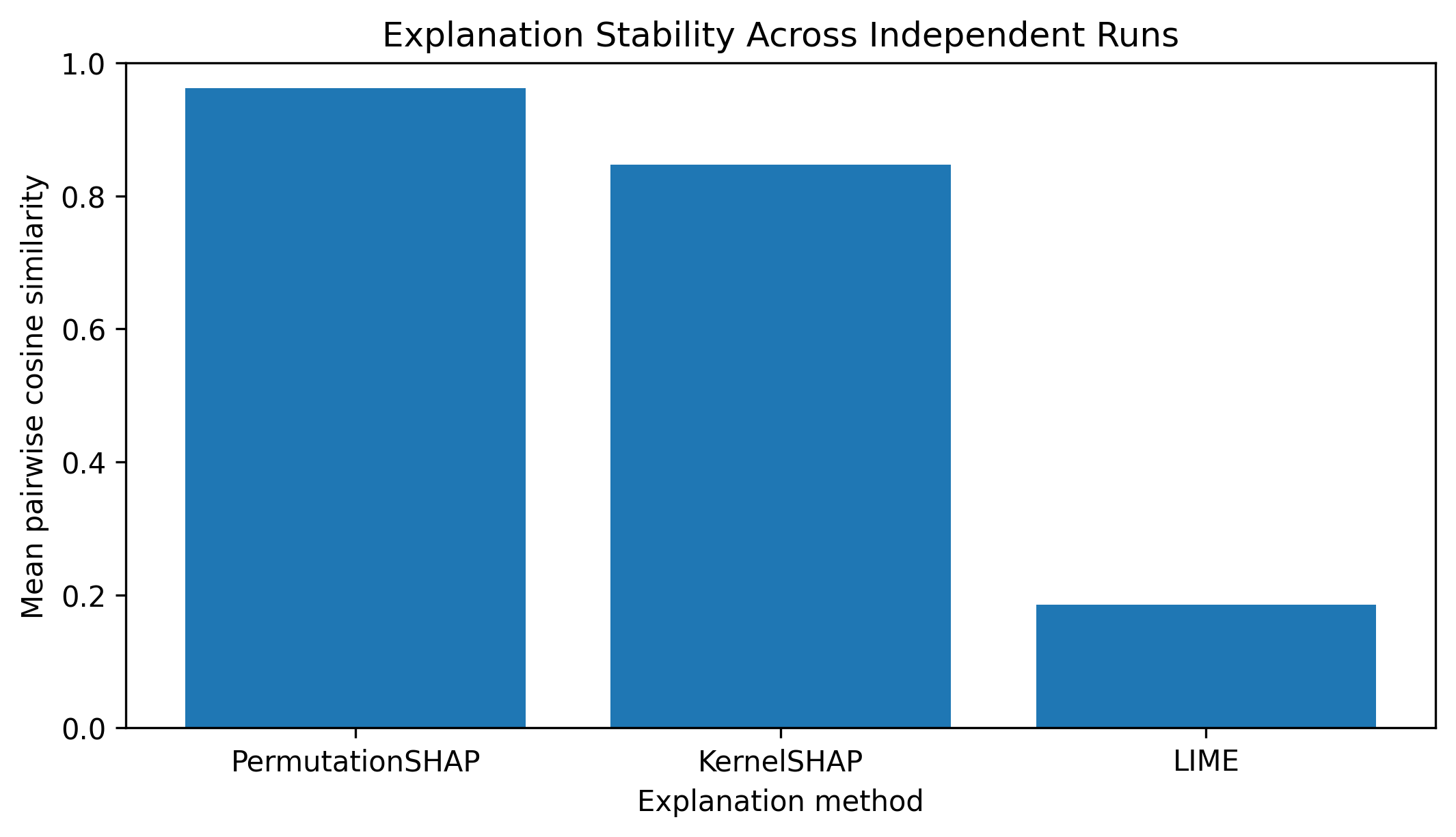}
\caption{Repeated-run explanation stability measured by mean pairwise cosine similarity.}
\label{fig:stability}
\end{figure}

The repeated-run experiment produces a substantially different ordering from the latency comparison. In the dedicated repeated-run experiment, mean pairwise cosine similarity is 0.962 for PermutationSHAP (SD 0.051), 0.847 for KernelSHAP (SD 0.200), and 0.185 for LIME (SD 0.265). Thus, the method with the lowest serving cost is not automatically the most repeatable. Figure~\ref{fig:stability} summarizes this result.

This result is consistent with the broader literature's warning that explanation reliability is a separate evaluation dimension. In a production setting, stability matters when explanations are persisted, compared across model versions, or reviewed by humans.

\subsection{Sampling and Concurrent Workloads}

The sample-size sensitivity experiment shows that computational budget affects absolute latency and can change the separation between methods. This supports reporting method rankings alongside the sampling regime, rather than treating an explainer's default configuration as an intrinsic measure of cost.

A scheduled-arrival microbenchmark on BreastCancer with a Random Forest illustrates how explainer choice affects observed latency under concurrent requests. With LIME at 50 offered requests/s, three three-second runs per worker configuration completed all requests without failures. Median p95 end-to-end latency was 8.41 ms with two workers and 7.37 ms with four. TreeSHAP sustained offered rates of 50, 200, and 500 requests/s in three three-second runs per rate, with no rejections or failures; median p95 latency was 1.16, 0.74, and 0.72 ms, respectively. These short, local microbenchmarks characterize the tested configurations only and should not be interpreted as production capacity guarantees.

A supplemental 10-instance Random Forest comparison measured TreeSHAP~\cite{treeshap2020} median latency (IQR) of 0.247 ms (0.056) on BreastCancer, 0.108 ms (0.014) on WineBinary, and 0.324 ms (0.083) on DigitsBinary.

On Adult, Logistic Regression and Random Forest achieved accuracies of 0.851 and 0.860 and ROC-AUC scores of 0.904 and 0.912, respectively. Across the seven evaluated model--explainer combinations, median latency ranged from 0.666 to 22.431 ms; LIME was fastest in both model families. One LR+PermutationSHAP execution took 5.19 s, illustrating the sensitivity of mean latency to outliers. This mixed-type benchmark broadens the evaluation to a more realistic data setting, but does not establish scalability to million-row datasets or production capacity.

\subsection{Selective Explanation and Pareto Trade-offs}
\begin{figure}[t]
\centering
\includegraphics[width=\columnwidth]{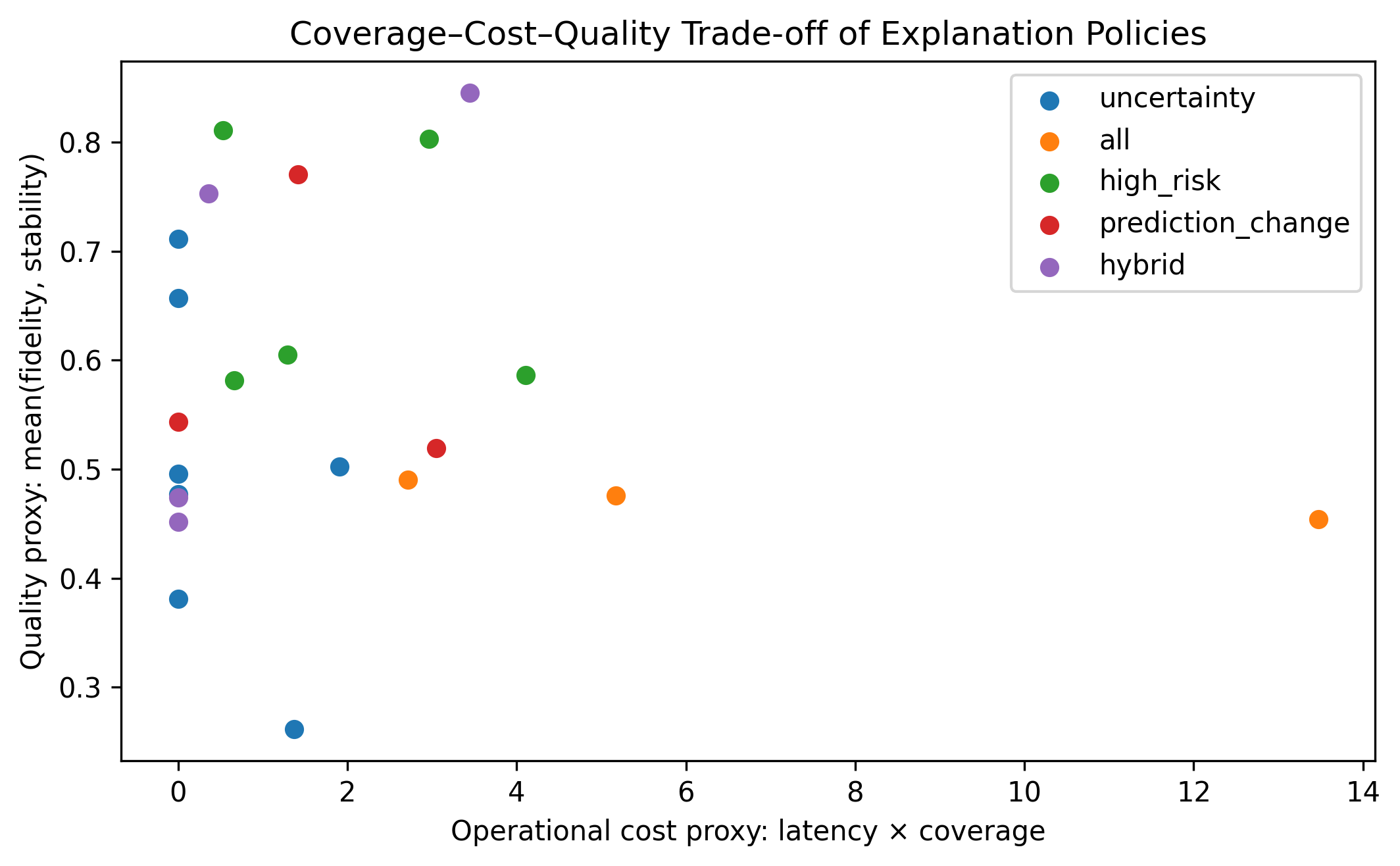}
\caption{Cost--quality Pareto analysis of explanation policies.}
\label{fig:pareto}
\end{figure}

Selective policies reduce explanation workload by reducing coverage. In the benchmark summary, the observed average coverage is approximately 100\% for the all-predictions policy, 6.7\% for uncertainty-triggered explanation, 4.4\% for prediction-change triggering, 22.2\% for high-risk triggering, and 30.0\% for the hybrid policy. Figure~\ref{fig:pareto} shows the resulting cost--quality frontier.

The practical implication is not that one policy is universally optimal. Instead, explanation coverage should be treated as an explicit service requirement. An audit-oriented application may require full coverage, while an investigation workflow may obtain most of its value from explanations concentrated on uncertain or high-risk predictions.

\section{Discussion and Production Implications}
The experiments suggest separating prediction serving from explanation serving. Prediction latency should remain the primary service-level objective, while explanation generation should have its own latency, throughput, queue, failure-rate, and stability metrics. A production system can then select an explanation policy according to its available compute budget and downstream need.

The five policies provide a simple operational vocabulary. ``Explain all'' maximizes coverage but consumes the most resources. Triggered policies concentrate resources on a smaller population. The correct threshold depends on the application, and the threshold itself should be monitored because changes in traffic or model behavior can alter the effective coverage and cost.

Our main contribution is therefore a measurement protocol: measure isolated explanation cost; repeat explanations to measure stability; vary computational budget; test real concurrency; then compare explanation policies on a cost--quality frontier. This protocol can be applied to additional explainers and production platforms without changing the underlying prediction model.

\subsection{What the Results Do and Do Not Establish}
The experiments establish a reproducible operational comparison, not a
universal ranking of XAI methods. In particular, the large stability gap
between the repeated-run methods is an observation for the chosen datasets,
models, and sampling settings. It is useful because stability is often
ignored when an explainer is benchmarked only by average latency, but it does
not imply that every implementation of PermutationSHAP will be more reliable
than every implementation of LIME.

The same caution applies to concurrency. A throughput curve measured on a
pre-warmed local worker pool cannot predict the exact throughput of a cloud
service. Its value is diagnostic: it demonstrates that contention and
initialization can change the relationship between isolated latency and
serving capacity. A production team should therefore repeat the same protocol
on its actual deployment infrastructure before setting an explanation service
level objective.

\section{Reproducibility and Monitoring Protocol}
The benchmark is designed so that a production team can reproduce the
comparison without changing the predictive task. The minimum protocol consists
of six steps. First, freeze the model version, explainer version, background
data, and explanation parameters. Second, measure prediction and explanation
latency independently on the same held-out sample. Third, repeat a fixed set
of explanations to obtain a stability distribution rather than a single
example. Fourth, repeat the latency measurement at multiple sampling budgets.
Fifth, submit concurrent requests and record achieved throughput and wall-clock
makespan. Sixth, evaluate the explanation policy using coverage and the same
quality proxies used for the explainer comparison.

This protocol also provides a practical monitoring schema. Each explanation
event can record the model version, explainer version, policy identifier,
request timestamp, prediction score, explanation latency, and whether an
explanation was generated. Aggregating these fields over time makes it
possible to detect changes in explanation coverage or latency after model
retraining. Stability can be sampled rather than measured on every request,
which limits monitoring overhead.

A production deployment can then define separate thresholds for prediction and
explanation. For example, a prediction service may require a strict p95
latency objective, while an explanation service may have a looser objective
because explanations are generated asynchronously. Queue depth and worker
utilization provide additional signals when the offered workload approaches
capacity. If explanation generation begins to threaten prediction capacity,
the system can temporarily reduce explanation coverage through the policy
layer rather than changing the predictive model.

The benchmark also exposes a useful distinction between \emph{coverage} and
\emph{availability}. A policy may intentionally explain only a small fraction
of predictions, but those selected explanations should still meet the
application's reliability requirements. Thus, a lower-cost policy is not
automatically better: its value depends on whether the cases it excludes are
acceptable to leave unexplained. This is particularly important for audit and
high-risk decision workflows, where coverage is itself an accountability
requirement.

Finally, the framework is intended to support longitudinal evaluation. An
explainer can be stable on a fixed test set while its production workload
changes substantially after a traffic shift or model update. Re-running the
same measurements periodically therefore provides a simple way to distinguish
changes in model behavior from changes in explanation-system behavior. This
longitudinal view is a natural extension of conventional model monitoring and
is one reason we treat explanation generation as a first-class production
component.

\section{Practical Design Recommendations}
The results support several concrete recommendations for production XAI.
First, explanation generation should have an explicit resource budget and
separate service objectives from prediction serving. Mean and tail latency,
queue depth, worker utilization, and explanation failures should be monitored
independently. This prevents explanation traffic from silently consuming the
capacity required to maintain prediction latency.

Second, the explanation policy should be separated from the predictive model
and explainer implementation. The policy experiment shows that coverage can
change substantially without changing either component. This allows a system
to reduce explanation coverage during load spikes without retraining or
changing the prediction model. The appropriate policy depends on whether the
application prioritizes full audit coverage, investigation of uncertain cases,
or concentration on high-risk predictions.

Third, stability should be monitored as a quality signal. A fixed validation
cohort can be re-explained periodically to detect changes after model,
explainer, or dependency updates, while latency and coverage can be monitored
continuously. The concurrency curve should also be measured directly before
setting capacity limits because single-request latency does not guarantee
linear multi-worker scaling.

Finally, method selection should be based on a cost--quality frontier rather
than a single offline explanation score. The same explainer can have a
different operational profile across models, and the same explainer can be
used at very different effective workloads through policy selection. A
practical lifecycle is therefore: benchmark candidate explainers and policies
before release, establish latency/coverage/stability baselines, monitor those
metrics independently in production, and rerun the benchmark after model or
explainer changes.
\section{Limitations}
Human evaluation is a limitation of the current study. We evaluate the
computational and operational properties of explanation methods, but do not yet
assess human comprehension or usefulness. A human-centered evaluation with
practitioners and end users is planned as the next stage of this work,
including assessing whether the observed differences in latency and stability
translate into meaningful differences in practical use.

The fair computational-budget comparison covers Logistic Regression and
Random Forest only because equivalent evaluation-count instrumentation was
not available for the MLP. Adult/Census Income adds 48,842 mixed-type records,
but explanations were timed on only 50 test instances and two model families;
it improves dataset realism without establishing production-scale serving.
The scheduled-arrival measurements reported in Section~V-G comprise
three 3-second repetitions per condition: TreeSHAP at 50, 200, and
500 requests/s with two workers, and LIME at 50 requests/s with two and
four workers.
Experiments ran in a container exposing 5 CPUs and about
5.8 GiB RAM on an AMD EPYC 9V74 host, with Python 3.13.5, SHAP 0.50.0,
scikit-learn 1.8.0, NumPy 2.3.5, and pandas 2.2.3. Fidelity is a perturbation
proxy, stability measures repeatability rather than human usefulness, and the
concurrency test does not model a full cloud deployment with network and
autoscaling effects. 

\section{Conclusion}
Explanation generation should be treated as a separately measured computation. Our controlled benchmark shows that latency, stability, computational budget, and coverage yield different trade-offs across explainers and policies. The released code supports further evaluation on larger datasets and under measured concurrent load.

\section*{Acknowledgment}
This publication has emanated from research conducted with the financial support of Taighde \'{E}ireann -- Research Ireland, under Grant number [23/RC/13506] at Rinn Artificial Intelligence.

\balance

\begin{thebibliography}{00}\tiny
\bibitem{ribeiro2016} M. T. Ribeiro, S. Singh, and C. Guestrin, ``Why should I trust you? Explaining the predictions of any classifier,'' in \emph{Proc. ACM SIGKDD}, 2016, pp. 1135--1144.
\bibitem{lundberg2017} S. M. Lundberg and S.-I. Lee, ``A unified approach to interpreting model predictions,'' in \emph{Advances in Neural Information Processing Systems}, 2017, pp. 4765--4774.
\bibitem{doshi2017} F. Doshi-Velez and B. Kim, ``Towards a rigorous science of interpretable machine learning,'' arXiv:1702.08608, 2017.
\bibitem{guidotti2018} R. Guidotti, A. Monreale, S. Ruggieri, F. Turini, G. Giannotti, and D. Pedreschi, ``A survey of methods for explaining black box models,'' \emph{ACM Computing Surveys}, vol. 51, no. 5, 2018.
\bibitem{alvarez2018} D. Alvarez-Melis and T. S. Jaakkola, ``On the robustness of interpretability methods,'' arXiv:1806.08049, 2018.
\bibitem{amparore2021} E. G. Amparore, A. Perotti, and P. Bajardi, ``To trust or not to trust an explanation: using LEAF to evaluate local linear XAI methods,'' \emph{PeerJ Computer Science}, vol. 7, e479, 2021.
\bibitem{adebayo2018} J. Adebayo, J. Gilmer, M. Muelly, I. Goodfellow, M. Hardt, and B. Kim, ``Sanity checks for saliency maps,'' in \emph{Advances in Neural Information Processing Systems}, 2018.
\bibitem{velmurugan2025} M. Velmurugan, C. Ouyang, Y. Xu, R. Sindhgatta, B. Wickramanayake, and C. Moreira, ``Developing guidelines for functionally-grounded evaluation of explainable artificial intelligence using tabular data,'' \emph{Engineering Applications of Artificial Intelligence}, vol. 141, 109772, 2025.
\bibitem{fastshap2022} J. Jethani, A. Sudarshan, M. Covert, S. Lee, and R. Ranganath, ``FastSHAP: Real-time Shapley value estimation,'' in \emph{Proc. Int. Conf. Machine Learning}, 2022.
\bibitem{tekkesinoglu2026} S. Tekkesinoglu, M. Wagner, and P. Runeson, ``The role of explainability throughout the MLOps lifecycle: review and research agenda,'' \emph{Frontiers in Computer Science}, vol. 8, 1737008, 2026.
\bibitem{adultuci} B. Becker and R. Kohavi, ``Adult,'' UCI Machine Learning Repository, 1996, doi: 10.24432/C5XW20.
\bibitem{treeshap2020} S. M. Lundberg, G. Erion, H. Chen, A. DeGrave, J. M. Prutkin, B. Nair, R. Katz, J. Himmelfarb, N. Bansal, and S.-I. Lee, ``From local explanations to global understanding with explainable AI for trees,'' \emph{Nature Machine Intelligence}, vol. 2, pp. 56--67, 2020.
\end{thebibliography}
\end{document}